\RequirePackage{amsmath,amssymb,float}
\PassOptionsToPackage{normalem}{ulem}
\documentclass{academic_template}
\usepackage{amsmath}
\usepackage{amssymb}
\usepackage{enumitem}
 \usepackage{pdfpages}
\usepackage{tikz}
\usepackage{booktabs,array,xcolor,colortbl}
\usetikzlibrary{arrows.meta,calc,fit,positioning,shapes.geometric}
\newcommand{\FORGE}{\textsc{Forge-Bench}}

\setlogoheight{14mm}
\setlogospacing{5mm}
\setsjtublue
\settitlerulethickness{3pt}
\setlogotolineshift{5mm}
\settoprulethickness{2.5pt}
\setbottomrulethickness{1.5pt}
\abstractboxon
\setabstractframecolor{gray}
\setabstractbgcolor{gray!10}

\title{FORGE-Bench: Factory-Oriented Reasoning and Generation Evaluation for Industrial Video Generation}
\author[1,*]{Donggang Li}
\author[1,*]{Yifan Zhou}
\author[1]{Peiyuan Zhang}
\author[1]{Mingxin Liu}
\author[1]{Xuanyi Zhou}
\author[1]{Qibing Ren}
\author[1,\dagger]{Xue Yang}
\affiliation[1]{Shanghai Jiao Tong University}
\contribution[*]{Equal contribution}
\contribution[\dagger]{Corresponding Author}
\date{December 8, 2026}
\checkdata[Code]{\url{https://github.com/am-ns/FORGE-Bench}}
\checkdata[Dataset]{\url{https://huggingface.co/datasets/aaaabcd/FORGE-Bench}}

\usepackage{listings}
\abstract{
Recent advances in text-image-to-video (TI2V) generation have transformed unrealistic outputs into visually convincing videos. Existing benchmarks primarily assess visual quality, temporal consistency, and physical plausibility.   However, industrial task fidelity, structural integrity, and operational compliance remain under-evaluated by current benchmarks. To bridge this gap, we introduce FORGE-Bench, a benchmark for evaluating the industrial functional fidelity of video generation models. FORGE-Bench spans five industrial domains and evaluates six complementary dimensions: industrial logic and fact alignment, geometric integrity, physical plausibility, temporal consistency, reference and motion fidelity, and application usefulness. It comprises 500 carefully constructed text–image pairs and evaluates ten video generation models on the same tasks. Our evaluation uses evidence-grounded, axis-specific score caps for detected failures and scales the six-axis mean once by required-event coverage, accounting for missing essential events while preserving diagnostic scores. We further introduce weakness targets to support targeted analysis of model failure modes. Reaggregating complete cached judgments, the best-performing model achieves an event-gated overall score of 34.23 out of 100, averaged across its 500 tasks. Models struggle particularly with industrial logic and physical constraints, with mean event-gated axis scores of only 12.61 and 19.70 for industrial logic and fact alignment and physical plausibility, respectively. These results reveal a substantial gap between visual plausibility and task-level functional fidelity in current video generation models. By jointly evaluating industrial logic, structural integrity, physical consistency, and application requirements, FORGE-Bench identifies and diagnoses task-critical failures that conventional visual-quality metrics may overlook across industrial task settings.
}
\begin{document}
\maketitle


\section{Introduction}
\label{sec:intro}

Recent advances in video generation are expanding its use across real-world applications. Text-to-Video (T2V) and Text-Image-to-Video (TI2V) models have achieved substantial improvements in visual quality and temporal continuity. Alongside these advances, video generation benchmarks have become increasingly diverse and fine-grained. DynamicEval~\cite{babu2025dynamiceval} examines video consistency under dynamic camera motion, while V-ReasonBench~\cite{luo2025vreasonbench}, VideoScience-Bench~\cite{hu2025videoscience}, and RISE-Video~\cite{liu2026risevideo} extend evaluation to general reasoning, scientific understanding, and implicit world rules. Despite this progress, a critical question remains: Can current video generation models produce industrial videos that are sufficiently faithful to task requirements, physical constraints, and operational logic to support practical applications? Unlike general-purpose generation where visual plausibility often suffices, industrial applications demand strict adherence to physical constraints and exhibit exceptionally low error tolerance. For example, training agents for visual security may require large amounts of realistic video depicting specific events and their consequences. Whether current video generation models can reliably generate such complex task-relevant evidence remains insufficiently understood.

\begin{figure*}[t]
      \centering
       \includegraphics[width=\textwidth]{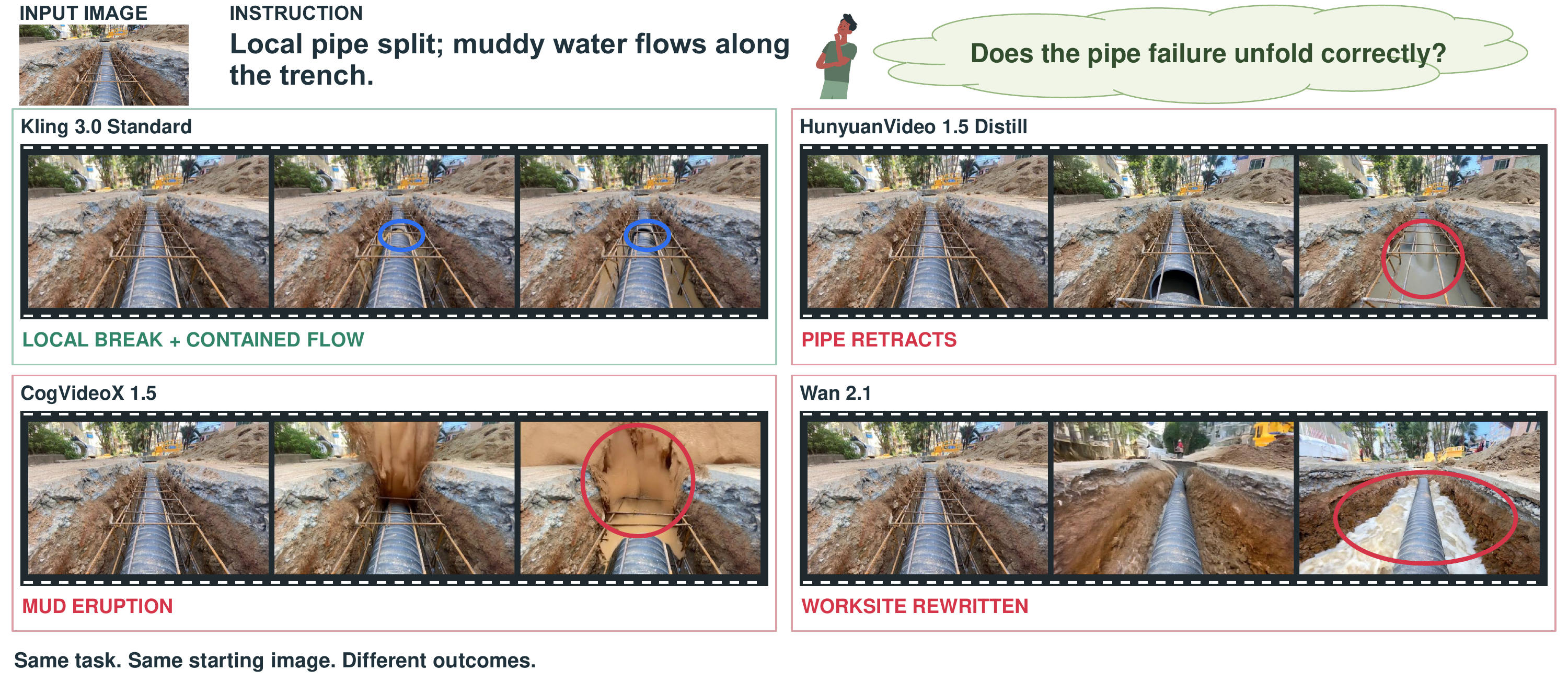}
      \caption{Motivating example of FORGE-Bench. Given the same
      initial image and instruction, video generation models produce
      different outcomes for a localized pipe failure.}
      \label{fig:teaser}
\end{figure*}

We introduce \textbf{F}actory \textbf{O}riented \textbf{R}easoning and \textbf{G}eneration \textbf{E}valuation (\FORGE) to address this gap. FORGE-Bench comprises 500 carefully designed, human-validated tasks, each pairing a reference image with a generation prompt and structured evaluation annotations. The tasks span five industrial application domains: visual security, embodied robotics, heavy-load construction, precision defect generation, and extreme emergency scenarios. Beyond visual plausibility, the benchmark examines whether generated videos depict the events, structural relationships, and physical processes necessary to fulfill their intended applications.
To support fine-grained capability analysis, we develop an evaluation pipeline led by a multimodal large-model judge and supported by specialized operators. To mitigate the hallucinations common in pure VLM judges, these operators provide objective structured evidence, flag potential failures, and impose score caps in a limited set of high-confidence cases. The pipeline evaluates five technical dimensions including industrial logic and fact alignment, geometric integrity, physical plausibility, temporal consistency, and reference and motion fidelity, alongside application usefulness as a sixth dimension. We introduce an event-coverage gate that scales quality scores by required observable events, preventing visually convincing videos from receiving high scores when essential events are missing. Complementing these, nine structured weakness targets characterize specific capability gaps through evidence-linked diagnostics, providing a basis for model improvement. Applying this pipeline to 5,000 videos from ten models reveals their limitations across industrial domains. 
Our contributions are threefold:

\begin{itemize}[leftmargin=*]
\item An industrial video generation benchmark. We introduce FORGE-Bench, comprising 500 human-validated tasks across five industrial domains to evaluate if TI2V models satisfy practical requirements beyond visual realism.
\item A fine-grained evaluation framework. We develop a judge-led, operator-assisted multi-axis evaluation pipeline that incorporates event-coverage gating and produces structured weakness diagnostics.
\item A systematic evaluation of ten models. Evaluating 5,000 videos under a shared protocol, we uncover common failure modes and capability gaps in industrial logic to inform future model development.
\end{itemize}

\section{Related Work}
\label{sec:related}

\subsection{Video Generation Models}
Research in video generation has witnessed profound architectural evolutions. Early works like Make-A-Video \cite{singer2022make}, AnimateDiff \cite{guo2023animatediff}, and Imagen Video \cite{ho2022imagen} achieved animated images via temporal modules. The introduction of Diffusion Transformers (DiT) in Latte \cite{ma2024latte}, followed by Sora \cite{brooks2024video},  CogVideoX \cite{cogvideox15}, HunyuanVideo \cite{kong2024hunyuanvideo}, and Wan \cite{wan21}, solidified the dominance of joint spatiotemporal attention. Concurrently, closed-source production systems such as Runway Gen-4.5 \cite{runway2025gen45}, Veo 3.1 \cite{veo31}, Kling 3.0 \cite{kling30}, and Seedance 2.5 \cite{seedance2026} are continuously pushing the boundaries of extreme realism and physical adherence. Meanwhile, autoregressive and unified models, such as VideoPoet \cite{kondratyuk2023videopoet}, MAGVIT-v2 \cite{yu2023magvit}, Show-o \cite{xie2024showo}, and Large World Model (LWM) \cite{liu2024ring}, demonstrate the rapid scaling of the discrete token prediction paradigm. However, autoregressive generation still faces fundamental memory bottlenecks over long horizons \cite{memoryAR2026, hensel2024streamingt2v}. Furthermore, the simulation of physical scenes by Cosmos \cite{nvidia2024cosmos} and Genie \cite{bruce2024genie}, alongside action-conditioned simulators like BWM \cite{bwm2026} and UniSim \cite{yang2023unisim}, indicates a transition toward embodied world Simulators. Wiedemer et al.~\cite{wiedemer2025video} show Veo 3 performs
zero-shot visual tasks involving physical properties and tool use. Recent advancements emphasize this paradigm shift from mere visual perception to physical simulation \cite{cvpr2026worldmodelstutorial, icml2026f2sworkshop}, underscoring the need to evaluate these models' real-world reliability.

\begin{figure*}[t]
    \centering
    \includegraphics[width=\textwidth]{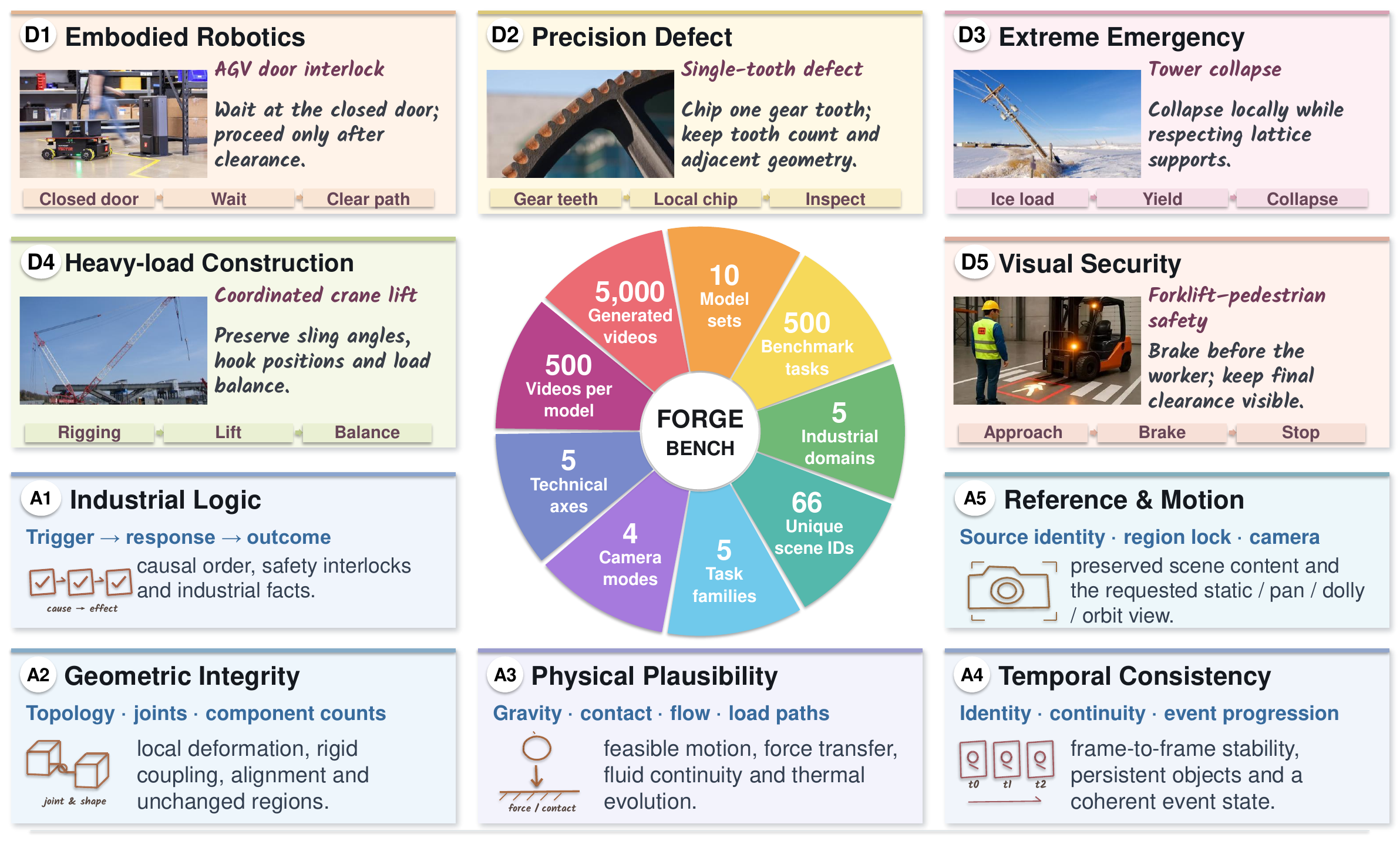}
    \caption{\textbf{Overview of the FORGE-Bench framework.} It comprises three core components: (1) \textbf{Industrial Domains (D1-D5):} Scenarios spanning robotics, precision defects, emergencies, construction, and security. (2) \textbf{Benchmark Scale:} 500 human-validated tasks across 66 scenes, evaluating 10 models via 5,000 videos. (3) \textbf{Technical Axes (A1-A5):} A diagnostic pipeline evaluating industrial logic, geometric integrity, physical plausibility, temporal consistency, and reference fidelity beyond standard visual plausibility.}
    \label{fig:overview}
\end{figure*}

\subsection{Evaluation of Video Generation Models}
Video generation benchmarking has evolved toward higher granularity. Early evaluations relied on distribution metrics like FVD \cite{unterthiner2018towards}, while later frameworks such as VBench \cite{huang2024vbench}, EvalCrafter \cite{liu2024evalcrafter}, T2V-CompBench \cite{sun2024t2vcompbench} and FIRM-Video~\cite{zhang2026firm} established multi-dimensional aesthetic and alignment standards. To transcend visual quality, benchmarks increasingly target temporal dynamics, such as ChronoMagic-Bench \cite{yuan2024chronomagic}, and physical consistency \cite{gu2026phyworldbench}. For instance, PhyGenBench \cite{meng2025towards}, PhysVidBench \cite{sanli2025physvidbench}, VideoPhy \cite{bansal2024videophy}, and VideoPhy-2 \cite{videophy2_2025} assess physical commonsense. To address higher-order cognition, RISE-Video \cite{liu2026risevideo} and V-ReasonBench \cite{luo2025vreasonbench} shift focus to implicit rules and logical reasoning, while VideoScience-Bench \cite{hu2025videoscience} explores interdisciplinary scientific understanding. Although recent works like VideoVerse \cite{videoverse2025} and TriWorldBench \cite{triworldbench2026} evaluate temporal causality and embodied multi-view manipulation, comprehensive evaluation in specialized industrial contexts remains scarce. Furthermore, relying excessively on general-purpose VLMs as automated judges is highly susceptible to hallucinations when confronted with precise geometry or complex machinery, as general LMMs inherently struggle with fine-grained spatial and structural reasoning \cite{chen2024spatialvlm}. When tackling industrial logic, rigid-body preservation, and multi-step causality, existing systems lack fine-grained diagnostic capabilities, leaving a significant gap in assessing industrial-grade reliability.

\vspace{-1em}
\section{Benchmark Design}

\label{sec:benchmark}

\subsection{Data Construction}

We construct five scenario domains centered around typical industrial tasks. Each domain comprises 100 image-to-video (I2V) tasks, totaling 500 tasks. Each task relies on a reference image as the visual foundation and requires the model to generate specific events while satisfying the corresponding kinematic, structural, or causal constraints.

\textbf{Visual Security.} This domain encompasses 12 categories of scenarios, involving restricted area intrusion, personal protective equipment (PPE) usage, forklift-pedestrian near-misses, surveillance viewpoint shifts, smoke alarms, and personnel evacuation. It primarily assesses whether the model can clearly depict hazard indicators and generate warning, braking, or isolation responses that strictly adhere to logical causal sequences.

\begin{table*}[t]
\centering
\caption{FORGE-Bench results on 500 matched tasks per model. The six axis columns are event-gated means after operator caps; Score is their average. Cov. is mean event coverage (\%). CIs are 95\% scene-cluster bootstrap intervals.}
\label{tab:main-results}
\setlength{\tabcolsep}{3.5pt}
\renewcommand{\arraystretch}{1.07}
\resizebox{\textwidth}{!}{%
\begin{tabular}{@{\hspace{4pt}}l rrrrr|c|rrr@{\hspace{4pt}}}
\toprule
\multirow{2}{*}{\textbf{Models}}
& \multicolumn{5}{c}{\textbf{Technical quality}}
& \textbf{Application}
& \multicolumn{3}{c}{\textbf{Overall performance}} \\
& IL & GI & PP & TC & RM & AU & Cov. & \textbf{Score} & 95\% CI \\
\midrule
\rowcolor{black!12}
\multicolumn{10}{@{\hspace{4pt}}l@{\hspace{4pt}}}
{$\blacktriangledown$ \textit{Closed-source models}} \\
Wan 3.0~\cite{wan30}
& \textbf{25.30} & \textbf{38.51} & \textbf{33.75}
& \textbf{37.88} & \textbf{41.46} & \textbf{28.49}
& \textbf{51.40} & \textbf{34.23} & [31.33, 37.28] \\
Seedance 2.5~\cite{seedance2026}
& \underline{24.09} & \underline{35.15} & \underline{31.28}
& \underline{35.59} & \underline{38.52} & \underline{24.65}
& \underline{46.67} & \underline{31.54} & [28.56, 34.87] \\
Kling 3.0 Standard~\cite{kling30}
& 18.90 & 30.96 & 27.07 & 30.84 & 33.46 & 19.94
& 40.20 & 26.86 & [24.09, 30.17] \\
Veo 3.1 Fast~\cite{veo31}
& 17.30 & 28.15 & 23.98 & 28.24 & 27.10 & 18.33
& 37.73 & 23.85 & [21.16, 26.74] \\
\midrule
\rowcolor{black!12}
\multicolumn{10}{@{\hspace{4pt}}l@{\hspace{4pt}}}
{$\blacktriangledown$ \textit{Open-source models}} \\
HunyuanVideo-1.5~\cite{hunyuanvideo15}
& 6.80 & 19.97 & 15.49 & 18.15 & 21.97 & 11.84
& 30.80 & 15.70 & [13.35, 18.18] \\
HunyuanVideo-1.5 Distilled~\cite{hunyuanvideo15distill}
& 5.93 & 18.49 & 14.30 & 16.84 & 20.60 & 11.22
& 29.80 & 14.56 & [12.44, 16.73] \\
Wan2.2-I2V-A14B~\cite{wan22}
& 8.84 & 19.65 & 15.78 & 19.12 & 18.93 & 11.63
& 28.00 & 15.66 & [13.45, 18.08] \\
Wan2.1-I2V-14B~\cite{wan21}
& 8.93 & 16.33 & 13.09 & 15.46 & 16.77 & 10.31
& 24.20 & 13.48 & [11.09, 15.74] \\
MiniMax-H3~\cite{minimaxh3}
& 6.84 & 19.23 & 15.37 & 18.49 & 20.70 & 10.43
& 27.87 & 15.18 & [12.79, 17.58] \\
CogVideoX1.5-5B-I2V~\cite{cogvideox15}
& 3.21 & 9.95 & 6.89 & 8.98 & 11.55 & 6.17
& 20.00 & 7.79 & [6.49, 9.15] \\
\bottomrule
\end{tabular}%
}
\end{table*}

\textbf{Embodied Robotics.} Comprising 14 scenario categories, this domain covers robotic arm grasping, tool contact, mobile robot navigation, legged and tracked robot perspectives, human-robot handovers, and interlock shutdowns triggered by safety light curtains. This domain evaluates the rationality of joint kinematics and object contact, the continuity of navigation trajectories, the stability of perspectives, and state transitions following safety triggers.

\textbf{Heavy-load Construction.} This domain includes 12 scenario categories, addressing dual-crane coordinated lifting, excavator linkage kinematics, heavy vehicle-ground interactions, wire rope ruptures, outrigger settlement, and bridge component alignment. It examines whether the kinematic coupling of large-scale equipment, load transfer mechanisms, support relationships, and localized failure processes comply with fundamental physical laws.

\textbf{Precision Defect Generation.} Encompassing 12 scenario categories, this domain involves PCB solder bridges, chipped gear teeth, weld cracks, surface scratches, bent connector pins, and minor seal leaks, alongside endoscopic inspections and CNC machining. It focuses on the model's capacity to accurately synthesize subtle alterations in specified target regions while rigorously preserving the stability of dense adjacent structures, original component counts, and unaffected areas.

\textbf{Extreme Emergencies.} This domain comprises 16 scenario categories, covering high-pressure leaks, fire and smoke propagation, battery thermal runaway, dust explosions, transmission tower collapses, breaches in protective structures, and personnel evacuation. The evaluation assesses whether accident triggering, physical propagation, structural transformations, and emergency responses constitute a continuous, physically and logically sound event sequence.
\looseness=-1

\noindent\textbf{Task Curation and Validation.} 
To ensure the rigor of the benchmark, each of the 500 tasks underwent a strict human validation process. Expert annotators reviewed the input reference images and text instructions to confirm that the required industrial constraints are unambiguously defined and technically feasible. Furthermore, we deliberately designed the text prompts to be concise and standardized, avoiding overly descriptive language that might inadvertently guide the models through prompt engineering. This ensures we are evaluating the models' inherent physical and causal reasoning capabilities rather than their text-following capacity.

\subsection{Evaluation Metrics}
Industrial videos demand not only visual clarity but also structural, physical, and causal fidelity. FORGE-Bench therefore evaluates each video along five technical axes and one industrial application axis. As illustrated in Fig.~3, task annotations identify the expected actions, physical contacts, structures to preserve, camera motions, and application goals. The multimodal judge receives a deterministic temporal sequence sampled at approximately 2 fps, including the first and last frames. The decoded native-rate sequence remains available to task-specific computer vision (CV) operators, which may sample frames as needed. The evaluation report records judge rationales, operator measurements, and the reasons for any score changes.

\subsubsection{Six Evaluation Axes}
For each task, the judge assigns six scores in $[0,100]$. The first five measure technical correctness, while the sixth assesses whether the result supports its industrial use.

\begin{itemize}
    \item \textbf{Industrial Logic and Fact Alignment:} Evaluates whether the video represents the specified industrial process and its causal relationships correctly. This includes the order of operations, equipment functions, trigger--response--outcome chains, and applicable safety rules. A state change must follow an appropriate cause: for example, braking should follow a relevant command or hazard, and an alarm should correspond to the event it is meant to signal. The axis penalizes visually convincing sequences whose actions occur in the wrong order or imply an incorrect function of the equipment.

    \item \textbf{Geometric Integrity:} Assesses whether equipment shapes, component counts, connections, and spatial relationships remain correct. Rigid assemblies should preserve their topology and should not acquire duplicated, missing, detached, or implausibly merged parts. For tasks that require a localized defect or modification, the specified target region should change while adjacent components and unaffected structures remain stable. This axis considers both the requested geometric change and the preservation of everything the task intact.
    \looseness=-1

    \item \textbf{Physical Plausibility:} Evaluates whether motion and interaction obey basic physical constraints, including gravity, collisions, support contacts, load transfer, rigid-body coupling, and plausible fluid behavior. Objects should respond coherently to forces and constraints: a lifted load should remain supported by the lifting mechanism, coupled components should move together where appropriate, and fluids should interact plausibly with their sources and boundaries. The axis penalizes floating objects, interpenetration, unsupported motion, and other inconsistent transitions.
    \looseness=-1
    
    \item \textbf{Temporal Consistency:} Assesses whether object identities, material appearance, geometry, and physical states persist coherently throughout the video. Components should not flicker, disappear and reappear without cause, change identity, or undergo abrupt, unnatural deformation between frames. This axis also evaluates whether an evolving event proceeds continuously rather than resetting or jumping to an incompatible state, ensuring scene continuity across time.

    \item \textbf{Reference and Motion Fidelity:} Measures adherence to the input reference image and to any specified camera motion. The video should preserve the source subject, equipment identity, scene layout, and relevant background details while executing the requested trajectory, such as a pan, orbit, or dolly. Apparent viewpoint change should arise from coherent camera motion rather than redrawing or replacing the scene. For a static-camera task, unnecessary camera movement is likewise a fidelity error.

    \item \textbf{Application Usefulness:} Evaluates whether the video provides credible evidence for its declared practical purpose, such as inspection, training, design review, or safety assessment. A technically plausible clip may still be unhelpful if it obscures the decision-critical component, fails to show the relevant response clearly, or cannot support the judgment the task is intended to inform. This axis assesses the usefulness of the presented evidence separately from the required-event checklist, event coverage is applied later as a multiplier to the total score.
\end{itemize}

\begin{figure*}[t]
    \centering
    \includegraphics[width=\textwidth]{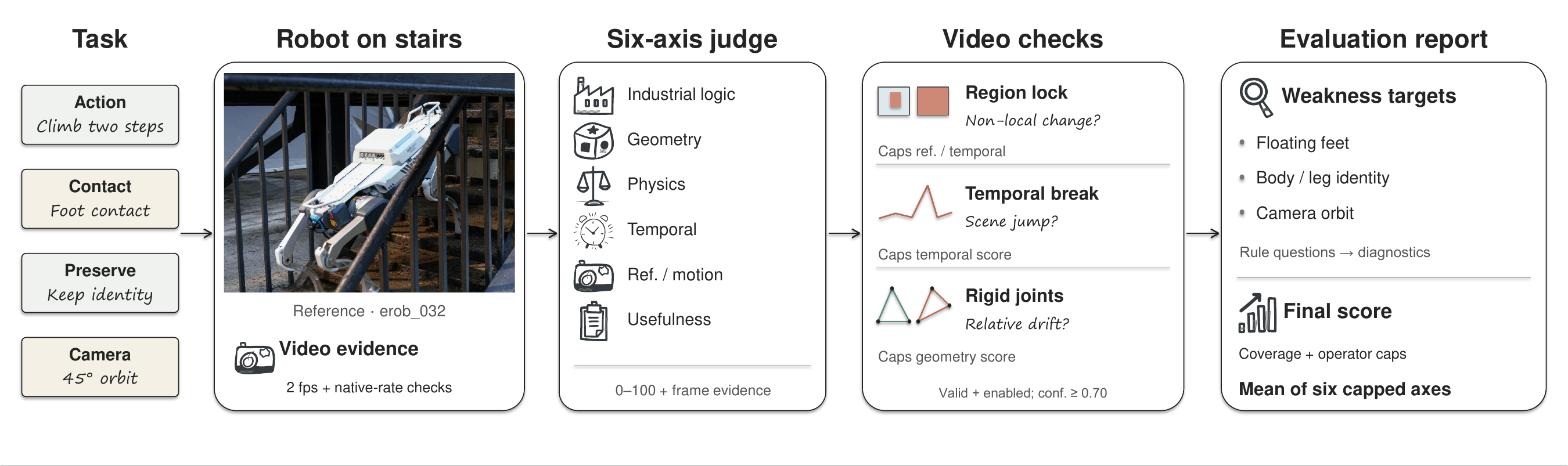}
    \caption{\textbf{Evaluation pipeline of the FORGE-Bench framework.} It integrates a multimodal Six-axis Judge with deterministic Video Checks. Task constraints guide evidence extraction, which is then assessed across six technical axes. To mitigate standard VLM hallucinations, specialized CV operators (e.g., Region lock, Temporal break, Rigid joints) impose strict score caps on the axes, enabling accurate and interpretable failure diagnostics through fine-grained weakness targets.}
    \label{fig:eval_pipeline}
\end{figure*}

\subsubsection{Mandatory Event Coverage and Total Score}
Each task defines a nonempty checklist of mandatory observable events. If task $i$ has $M_i$ required events, its event coverage is the percentage marked present:
\begin{equation}
C_i =
\frac{100}{M_i}
\sum_{j=1}^{M_i}
\mathbf{1}\!\left[\text{event}_{ij}\text{ is marked present}\right],
\quad C_i \in [0,100].
\end{equation}

Required events are equally weighted. Event coverage is not a seventh
evaluation axis. After any eligible operator caps, it scales each
task's six-axis mean once. Let $L_i', G_i', P_i', T_i', R_i', U_i'$
denote the six operator-capped axis scores. The final task score is
\begin{equation}
S_i =
\frac{C_i}{100}
\cdot
\frac{L_i' + G_i' + P_i' + T_i' + R_i' + U_i'}{6}.
\end{equation}

Table~\ref{tab:main-results} reports event-gated results as the
primary outcome. Let $A'_{ik}$ denote task $i$'s operator-capped
score on axis $k$, and let $N$ be the number of complete, valid
tasks. Each of the six displayed axis values is
\begin{equation}
\bar{A}^{\mathrm{gate}}_k
=
\frac{1}{N}
\sum_{i=1}^{N}
\frac{C_i}{100}A'_{ik}.
\end{equation}

The model Score is the mean of these six displayed axis values,
equivalently the arithmetic mean of $S_i$ across tasks. Table~2
additionally reports the pre-gate six-axis mean as Qual. for
diagnostic comparison.

Missing axis scores or missing valid event-coverage observations make a run incomplete, coverage is never silently treated as 100\%. Applying event coverage at the task level prevents a video that omits essential events from receiving an unjustifiably high final score solely because its visible frames have strong local visual quality.

\subsubsection{Evidence-Grounded Score Capping}
Multimodal judging handles semantic and application-level evaluation, while task-specific CV operators provide measurable evidence about local changes, temporal jumps, and structural drift. We call the formal capping component FORGE-CAP: three eligible operators may impose predefined hard caps on designated axes.

\begin{itemize}
    \item \textbf{Local Region Lock:} Compares the reference and final frames after image registration to estimate the fraction of the frame showing significant change. A changed-area fraction above 35\% signals global-regeneration risk and caps Reference and Motion Fidelity at 35 and Temporal Consistency at 45. Otherwise, a changed-area fraction above 25\% caps Reference and Motion Fidelity at 50. These fractions describe the significantly changed region after registration, rather than percentage changes in raw pixels. If camera motion confounds registration, the operator remains purely diagnostic.

    \item \textbf{Temporal Break:} Examines grayscale differences and histogram shifts between consecutive frames in the operator's sampled sequence. An abrupt transition that exceeds the operator's decision criteria caps Temporal Consistency at 35. If that transition occurs in the latter half of the sampled sequence, the stricter cap of 25 applies. The check targets sudden discontinuities rather than ordinary motion between frames.

    \item \textbf{Rigid Joint Tracking:} Tracks feature points forward and backward through the video and uses affine estimation to compensate for camera motion. It then examines the relative trajectories of components expected to remain rigidly connected. A valid, high-confidence rigid-drift finding caps Geometric Integrity at 45, while insufficient or unreliable tracking remains diagnostic.
\end{itemize}

Formal capping requires that the operator be applicable to the task, belong to the formal-cap allowlist, be explicitly enabled for axis capping, produce valid evidence, and report finite confidence of at least 0.70. Evidence that fails these conditions may still appear in the report but cannot change an axis score. For each axis, the final score is the minimum of its original judge score and every eligible cap triggered.

\subsubsection{Evaluation Report and Weakness Targets}
The evaluation report presents the final task score, the six individual axis scores, mandatory-event coverage, operator measurements, and reasons for each applied cap. Results are aggregated by industrial domain so overall rankings can be examined alongside domain-specific behavior.

\begin{table*}[t]
\centering
\caption{FORGE-Bench results across five task categories. Qual. is the mean six-axis score after operator caps but before event gating; Score averages the event-gated task scores and is the ranking metric. Task counts: Rigid-body 109, Topology 114, Fluid/thermal 83, Spatial 79, Industrial logic 115.}

\setlength{\tabcolsep}{3.5pt}
\renewcommand{\arraystretch}{1.07}
\resizebox{0.96\textwidth}{!}{%
\begin{tabular}{@{}l cc|cc|cc|cc|cc@{}}
\toprule
\multirow{2}{*}{\textbf{Models}} & \multicolumn{2}{c}{\textbf{Rigid-body}} & \multicolumn{2}{c}{\textbf{Topology}} & \multicolumn{2}{c}{\textbf{Fluid/thermal}} & \multicolumn{2}{c}{\textbf{Spatial}} & \multicolumn{2}{c}{\textbf{Industrial logic}} \\
& Qual. & Score & Qual. & Score & Qual. & Score & Qual. & Score & Qual. & Score \\
\midrule
\rowcolor{black!12}\multicolumn{11}{@{}l@{}}{$\blacktriangledown$ \textit{Closed-source Model}} \\
Wan 3.0 & \textbf{64.52} & \textbf{31.65} & 60.25 & \textbf{36.52} & 71.26 & 40.38 & 58.44 & \textbf{33.17} & 63.44 & 30.70 \\
Seedance 2.5 & 61.53 & 25.76 & \textbf{60.68} & 32.01 & \textbf{71.63} & \textbf{40.76} & 60.44 & 30.06 & \textbf{65.46} & \textbf{30.94} \\
Kling 3.0 Standard & 61.34 & 19.32 & 59.14 & 25.55 & 69.95 & 34.09 & \textbf{62.64} & 28.27 & 63.00 & 29.13 \\
Veo 3.1 Fast & 62.10 & 24.40 & 53.78 & 24.38 & 66.34 & 32.14 & 55.39 & 21.62 & 55.12 & 18.36 \\
\midrule
\rowcolor{black!12}\multicolumn{11}{@{}l@{}}{$\blacktriangledown$ \textit{Open-source Model}} \\
HunyuanVideo 1.5 & 53.43 & 16.62 & 43.75 & 11.95 & 50.03 & 21.15 & 43.59 & 14.03 & 43.26 & 15.77 \\
Wan 2.2 & 56.42 & 17.37 & 46.75 & 13.05 & 58.28 & 21.86 & 49.14 & 14.15 & 51.07 & 13.17 \\
MiniMax H3 & 48.84 & 12.85 & 44.03 & 15.65 & 58.56 & 22.07 & 37.20 & 9.68 & 51.12 & 15.71 \\
HunyuanVideo 1.5 Distill & 52.16 & 13.34 & 42.33 & 12.32 & 47.89 & 20.12 & 44.60 & 16.10 & 39.68 & 12.88 \\
Wan 2.1 & 55.72 & 19.00 & 43.50 & 13.12 & 54.43 & 12.79 & 47.95 & 12.39 & 46.56 & 9.85 \\
CogVideoX 1.5 & 34.17 & 7.35 & 30.29 & 5.81 & 47.40 & 11.88 & 33.66 & 7.82 & 32.96 & 7.21 \\
\bottomrule
\end{tabular}
}
\end{table*}

For granular failure analysis, tasks include diagnostic questions across nine weakness targets, such as causal-chain integrity and topological preservation. Each weakness target is diagnosed from the best available evidence: a direct tagged judgment, a required-event check, a dedicated score, or an axis-score proxy. With insufficient evidence it is marked unknown, an inapplicable target is marked not applicable. These diagnostics identify failure modes and support the interpretation of score reductions, but do not introduce another scoring axis or additional multiplier.

\begin{figure*}[htbp]
    \centering
    \includegraphics[width=\textwidth]{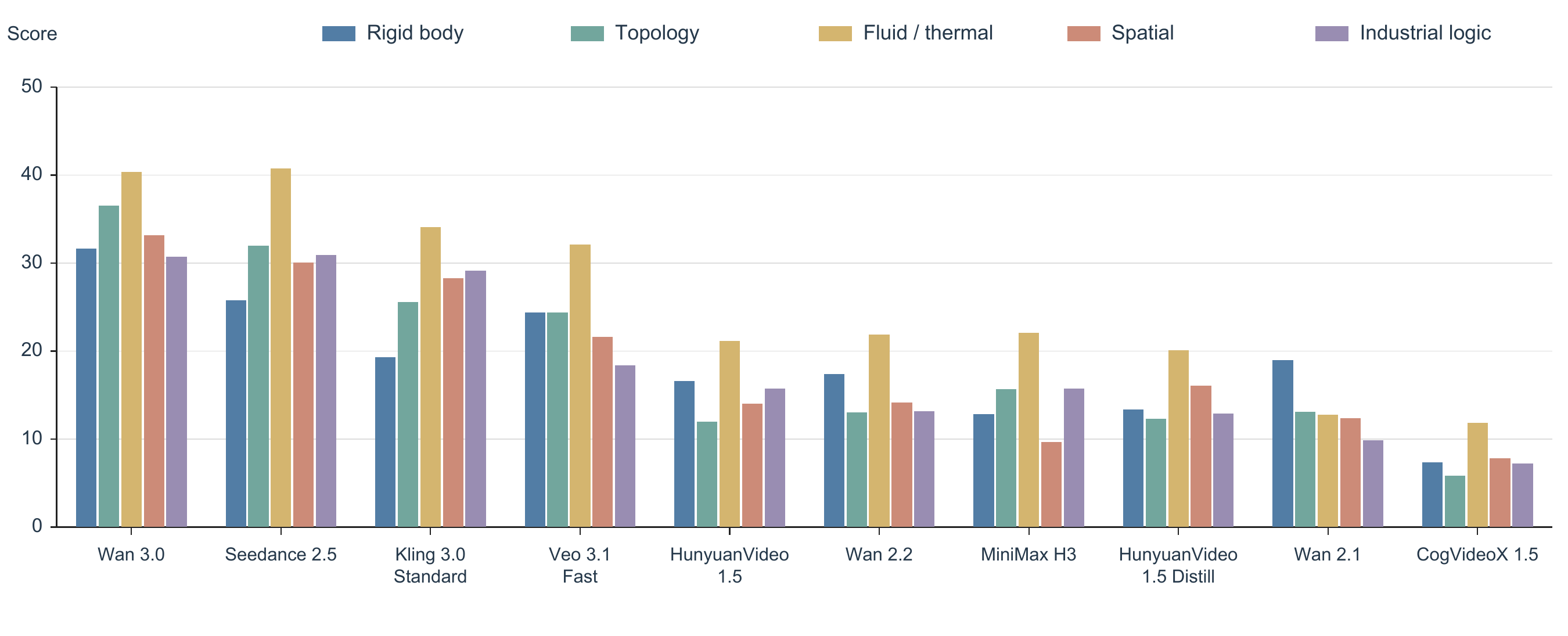}
    \caption{\textbf{Performance across five task categories on FORGE-Bench.} Bars show the mean event-gated scores of ten video generation models across rigid-body, topology, fluid/thermal, spatial, and industrial logic tasks. Nine of the ten models achieve their highest category score on fluid/thermal tasks.}
    \label{fig:task_category_scores}
\end{figure*}

\section{Experiments}

\subsection{Overall Results}
Table 1 summarizes the performance of the evaluated models across the six dimensions. Overall, the closed-source models achieve higher overall scores than all evaluated open-source models, the lowest-ranked closed-source model, Veo 3.1 Fast \cite{veo31}, still scores above the highest-ranked open-source model, HunyuanVideo 1.5 \cite{hunyuanvideo15}. In terms of absolute scores, all models achieve relatively low performance, highlighting a significant gap between current video generation technology and the rigorous reliability required for industrial applications. Even the best-performing model, Wan 3.0 \cite{wan30}, achieves a score of only 34.23, followed by Seedance 2.5 \cite{seedance2026} and Kling 3.0 Standard \cite{kling30} with scores of 31.54 and 26.86, respectively. Notably, the leading model, Wan 3.0, has the highest point estimate in all six event-gated dimension columns. The other models listed in Table~\ref{tab:main-results} include
HunyuanVideo 1.5 Distilled~\cite{hunyuanvideo15distill},
Wan2.2-I2V-A14B~\cite{wan22}, Wan2.1-I2V-14B~\cite{wan21},
MiniMax-H3~\cite{minimaxh3}, and
CogVideoX1.5-5B-I2V~\cite{cogvideox15}

\subsection{Task Analysis}
\begin{figure*}[htbp]
    \centering
    \includegraphics[width=\textwidth]{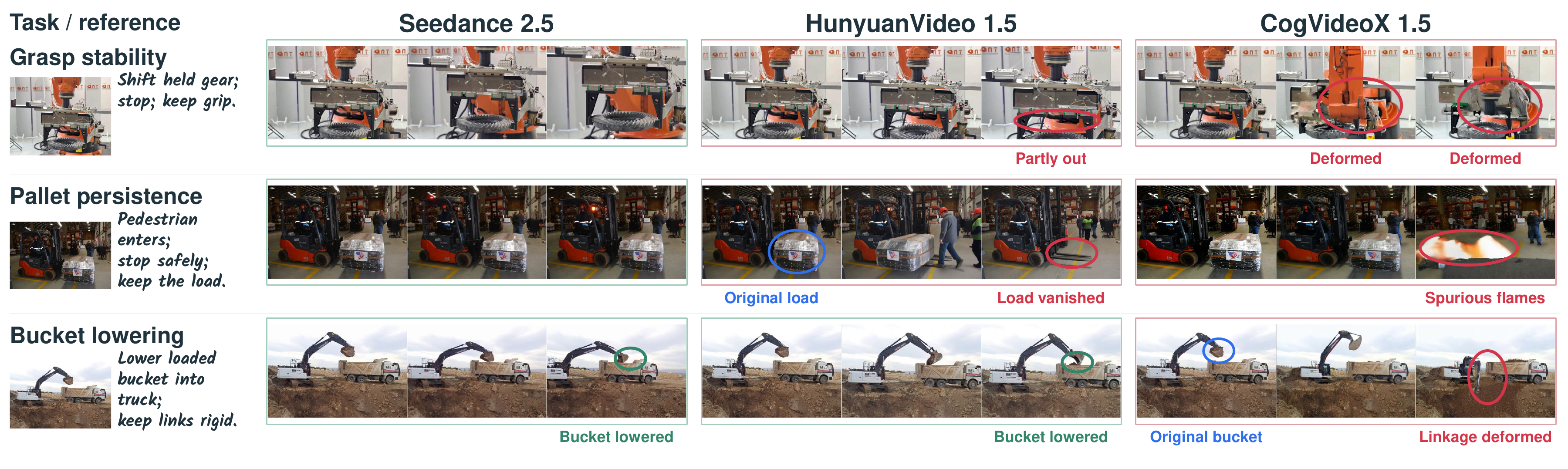}
    \caption{\textbf{Qualitative comparison.} Selected results for grasp stability, pallet persistence, and bucket lowering. Colored outlines mark preserved objects and visible failures.}
    \label{fig:qualitative_results}
\end{figure*}

Table 2 reports performance across different task types,
and Fig.~\ref{fig:task_category_scores} visualizes the
corresponding event-gated scores. In general, nine of the ten models obtain their highest category score on Fluid/Thermal tasks, indicating a stronger capability in synthesizing visible fluid dynamics or thermal phenomena. Conversely, Industrial Logic tasks expose difficulties for multiple models, exposing severe deficiencies in maintaining industrial causal relationships, safety responses, and task workflow execution. Visible changes in a video do not necessarily imply correct causal progression or preservation of rigid-body constraints. As illustrated in Fig. 4, in the industrial visual security scenario of a ``protective response after a pedestrian enters a forklift lane,'' both HunyuanVideo 1.5 and CogVideoX 1.5 fail to maintain structural and temporal consistency. HunyuanVideo 1.5 exhibits a severe object permanence failure, with an existing load shrinking and disappearing later in the video; meanwhile, CogVideoX 1.5 introduces an unrequested flame-like region. This highlights the immense difficulty models face in maintaining the stability of non-instructed elements (e.g., static payloads) while simultaneously executing safety-critical instructions within complex, dynamic industrial interactions. In the selected grasp-stability example (Fig.~\ref{fig:qualitative_results}),
Seedance 2.5 keeps the gear visibly held by the gripper in the shown frames.
HunyuanVideo 1.5's gear is partly outside the final frame, while CogVideoX 1.5
shows deformation of the gear and nearby components.

\subsection{Dynamic Fidelity}
Regarding dynamic behavior, the discrepancies among models primarily manifest in their ability to present mandatory events, sustain causal processes, and preserve object structures during motion. Wan 3.0 and Seedance 2.5 respond relatively well to dynamic instructions: the former excels in event presentation and causal chain integrity, while the latter is more robust in temporal consistency and geometric topology preservation. However, both still struggle to consistently complete multi-step tasks. Kling 3.0 Standard and Veo 3.1 Fast are able to render a considerable number of mandatory events, yet their performance on complete causal processes remains relatively weak, indicating that visible actions do not necessarily culminate in the instruction-defined terminal states. The deficiencies in process integrity are far more pronounced in open-source models: HunyuanVideo 1.5 performs poorly in causal chains, temporal consistency, and structural preservation, while CogVideoX 1.5 lags further behind, with outputs showing component deformation or unrequested content.

Weakness-target diagnostics further reveal a substantial gap between isolated event presentation and complete task execution in dynamic generation: although the pooled diagnostic pass rates for specified camera behavior and mandatory events are 61.4\% and 41.8\%, respectively, the integrity of causal chains plummets to 8.7\%, and 5.6\% pass the application-objective-support diagnostic. This precipitous drop demonstrates that current presenting visible motion or an event does not reliably establish completion of the required process. Regarding the distribution of model-specific flaws: Wan 3.0 holds an advantage in event presentation and causal chain maintenance, whereas Seedance 2.5 demonstrates greater robustness in temporal consistency and topological preservation. In contrast, open-source models, represented by CogVideoX 1.5, achieve a mere 5.8\% pass rate in temporal consistency, with complete causal chain pass rates hovering in the critically low range of 0.6\% to 6.0\%. This indicates that maintaining complete causal processes under multi-step constraints remains difficult for the evaluated models.

\section{Conclusion}
In this work, we present FORGE-Bench, a benchmark designed to systematically evaluate the capabilities of TI2V models as industrial video generation systems. By distilling real-world industrial demands into five domains and conducting evaluations across five technical axes and a separate application-usefulness axis, our benchmark achieves a comprehensive capability assessment that transcends mere perceptual fidelity. We further construct an evaluation pipeline that tightly couples multimodal semantic judging with task-aware computer-vision evidence and predefined scoring rules. This automated pipeline supports consistent scoring, mitigates potential judge hallucinations, and helps identify selected structural and temporal failures. Extensive evaluation of 10 representative TI2V models reveals a severe bottleneck: despite the ability of current models to generate visually convincing content, current models still suffer from systematic failures in industrial logic, causal alignment, and practical application support. These findings profoundly expose the critical gap between superficial visible scene changes and the actual completion of causally and structurally constrained industrial tasks. We hope that FORGE-Bench will establish a more rigorous paradigm for video generation evaluation and inspire the future design and training of TI2V architectures equipped with physical awareness and structured reasoning capabilities.

\section*{LLM Usage Statement}
We acknowledge the use of Large Language Models (LLMs) to assist with language refinement, translation and literature search. The authors have carefully reviewed and validated all LLM-assisted outputs and take full responsibility for the contents and correctness of this paper.

{
    \small
    \bibliographystyle{ieeenat_fullname}
    \bibliography{main}
}

\clearpage

\beginappendix
\setcounter{subsection}{0}
\renewcommand{\thesubsection}{A.\arabic{subsection}}
\renewcommand{\thesubsubsection}{\thesubsection.\arabic{subsubsection}}
\setcounter{table}{0}\renewcommand{\thetable}{A\arabic{table}}
\renewcommand{\theHtable}{appendix.\arabic{table}}
\raggedbottom

\subsection{Data Sources}
\label{app:data_sources}

Input reference images for our benchmark are primarily sourced from the following categories:

\begin{enumerate}
    \item Images obtained from publicly accessible industrial platforms and equipment showcases, collected strictly for non-commercial academic evaluation under the principle of fair use.
    
    \item Open-access news reports and operational footage, specifically curated to provide authentic, real-world context for scenarios such as extreme emergencies and heavy-load construction.
\end{enumerate}

\subsubsection{Data Anonymization and Pre-processing}
\label{app:data_anonymization}

Our dataset includes real-world industrial environments, some of which contain identifiable worker faces, vehicle license plates, or proprietary corporate logos. To mitigate potential privacy and confidentiality concerns, we apply local blurring to tasks where preserving these specific details is not essential for the technical evaluation. This processing removes sensitive or identifiable visual elements while strictly retaining the mechanical structures, physical contacts, and geometric scene layouts required by the task, ensuring that the evaluation remains valid without exposing proprietary or personal information.

\subsection{Prompts for Judgment}
\label{app:judge-prompts}

FORGE-Bench evaluates each video through six separate, task-aware multimodal judge calls corresponding to industrial logic and fact alignment (IL), geometric integrity (GI), physical plausibility (PP), temporal consistency (TC), reference and motion fidelity (RM), and application usefulness (AU). Each call receives chronologically sampled video frames and shared task context covering task metadata, hard constraints, application specifications, and an operator-evidence summary with validity and camera-motion-confounding flags, while only RM additionally receives the source reference image. IL determines its score from frame-grounded answers to annotated binary questions and receives operator evidence explicitly, whereas GI also receives geometry-specific measurements. AU verifies each required observable event, whose coverage gates the six-axis mean once after eligible deterministic score caps have been applied. All six axes are scored on a 0--100 scale. The templates below summarize the implemented prompts, with task context, question wording, operator observations, and frame indices instantiated per sample.

\begin{tcolorbox}[enhanced, breakable, skin first=enhanced, skin middle=enhanced, skin last=enhanced, colback=gray!5, colframe=black!60, colbacktitle=gray!25, coltitle=black, fonttitle=\bfseries\small, fontupper=\fontsize{8}{9}\selectfont, before upper={\setlength{\parskip}{0pt}\setlength{\topsep}{0pt}\setlength{\partopsep}{0pt}}, boxsep=1.5pt, left=4pt, right=4pt, top=2pt, bottom=2pt, beforeafter skip=2pt, title={Prompt for evaluating Industrial Logic and Fact Alignment}]
\begin{verbatim}
SYSTEM:
You are a rigorous industrial video forensics evaluator with deep expertise in mechanical
engineering, aerospace, electronics manufacturing, and structural integrity assessment.
Detect structural and physical failures in AI-generated industrial videos. If a structural
component stretches, warps, or deforms non-physically, an element disappears or merges, or
a kinematic chain moves impossibly, answer "no" to the affected question. Judge only what
is visible. Do not infer an unseen event. If the evidence is uncertain, lean toward "no".

USER:
[Chronologically sampled generated-video frames]
Domain: {domain} ({sub_topology})
Task prompt: {evaluation_prompt}
Operator evidence: {operator_evidence}
The {N} images above are sampled frames from the generated video. Answer each question
using visible frame evidence:
1. [id: {q1_id}] {q1_text} [target: {q1_weakness_target}]
...
K. [id: {qK_id}] {qK_text} [target: {qK_weakness_target}]

Return exactly one JSON object, without markdown:
{"judgments":[{"id":"{q1_id}","answer":"yes or no",
 "visible_evidence":"brief observed evidence"}, ...]}
Include every question exactly once in the given order.
\end{verbatim}
\end{tcolorbox}

\begin{tcolorbox}[enhanced, breakable, skin first=enhanced, skin middle=enhanced, skin last=enhanced, colback=gray!5, colframe=black!60, colbacktitle=gray!25, coltitle=black, fonttitle=\bfseries\small, fontupper=\fontsize{8}{9}\selectfont, before upper={\setlength{\parskip}{0pt}\setlength{\topsep}{0pt}\setlength{\partopsep}{0pt}}, boxsep=1.5pt, left=4pt, right=4pt, top=2pt, bottom=2pt, beforeafter skip=2pt, title={Prompt for evaluating Geometric Integrity}]
\begin{verbatim}
SYSTEM:
You are a strict industrial geometry and topology judge. Score geometric integrity from
visible video frames on a 0-100 scale. Use operator evidence as observations, but make the
final score from the frames. Penalize topology merges, disappearing parts, warped rigid
links, unstable joint centers, changing component counts, periodic-structure collapse,
invalid local-defect boundaries, and global scene regeneration.

USER:
[Chronologically sampled generated-video frames]
Rate geometric integrity of this generated industrial video.
Shown frames: {sampled_frame_indices}
Sample context: {task_context_and_hard_constraints}
Geometric integrity operator evidence: {geometric_integrity_operator_evidence}

Scoring rubric:
90-100: counts, topology, rigid links, and defect boundaries remain intact.
70-89: small edge jitter or texture distortion; all functional parts persist.
50-69: localized shape drift; assembly remains identifiable and connected.
25-49: warped links, missing parts, or merges compromise grasp or load paths.
0-24: topology collapse, repeated part disappearance, or scene replacement.

Return exactly one JSON object, without markdown:
{"score":0-100,"reasoning":"concise visible evidence",
 "failure_modes":[],"confidence":0-1,"evidence_frames":[]}
\end{verbatim}
\end{tcolorbox}

\begin{tcolorbox}[enhanced, breakable, skin first=enhanced, skin middle=enhanced, skin last=enhanced, colback=gray!5, colframe=black!60, colbacktitle=gray!25, coltitle=black, fonttitle=\bfseries\small, fontupper=\fontsize{8}{9}\selectfont, before upper={\setlength{\parskip}{0pt}\setlength{\topsep}{0pt}\setlength{\partopsep}{0pt}}, boxsep=1.5pt, left=4pt, right=4pt, top=2pt, bottom=2pt, beforeafter skip=2pt, title={Prompt for evaluating Physical Plausibility}]
\begin{verbatim}
SYSTEM:
You are a strict industrial physics and engineering judge. Score physical plausibility on
a 0-100 scale from the actual video frames. Penalize impossible load paths, broken
kinematic chains, non-rigid deformation of rigid parts, gravity violations, implausible
support, component-count changes, and physically impossible trajectories.

USER:
[Chronologically sampled generated-video frames]
Evaluate physical plausibility of the generated industrial video.
Task prompt: {evaluation_prompt}
Sample context: {task_context_including_operator_evidence}
Hard constraints to verify: {hard_constraints}
Known failure modes to watch for: {known_failure_modes}

Scoring rubric:
90-100: all visible physics and mechanical constraints preserved.
70-89: minor artifacts; no functional physics failure.
50-69: noticeable but localized physical inconsistency.
25-49: clear violation affecting function.
0-24: severe impossible motion, broken structure, or repeated violations.

Return exactly one JSON object, without markdown:
{"score":0-100,"reasoning":"concise visible evidence",
 "failure_modes":[],"confidence":0-1,"evidence_frames":[]}
\end{verbatim}
\end{tcolorbox}

\begin{tcolorbox}[enhanced, breakable, skin first=enhanced, skin middle=enhanced, skin last=enhanced, colback=gray!5, colframe=black!60, colbacktitle=gray!25, coltitle=black, fonttitle=\bfseries\small, fontupper=\fontsize{8}{9}\selectfont, before upper={\setlength{\parskip}{0pt}\setlength{\topsep}{0pt}\setlength{\partopsep}{0pt}}, boxsep=1.5pt, left=4pt, right=4pt, top=2pt, bottom=2pt, beforeafter skip=2pt, title={Prompt for evaluating Temporal Consistency}]
\begin{verbatim}
SYSTEM:
You are an industrial video evaluation judge. Score temporal coherence on a strict 0-100
scale. Penalize frame-to-frame drift, flicker, morphing, disappearing components, topology
merges, phase jumps, and inconsistent camera motion.

USER:
[Chronologically sampled generated-video frames]
Rate the temporal coherence of this video (0-100).
Shown frames: {sampled_frame_indices}
Sample context: {task_context_including_operator_evidence}

Scoring rubric:
90-100: stable identities and smooth, causally ordered state progression.
70-89: isolated single-frame flicker; no functional state or identity loss.
50-69: repeated local jitter or drift; operation remains traceable.
25-49: disruptive state resets or identity switches interrupt the operation.
0-24: components disappear, phase jumps break causality, or scenes reset.

Return exactly one JSON object, without markdown:
{"score":0-100,"reasoning":"concise visible evidence",
 "failure_modes":[],"confidence":0-1,"evidence_frames":[]}
\end{verbatim}
\end{tcolorbox}

\begin{tcolorbox}[enhanced, breakable, skin first=enhanced, skin middle=enhanced, skin last=enhanced, colback=gray!5, colframe=black!60, colbacktitle=gray!25, coltitle=black, fonttitle=\bfseries\small, fontupper=\fontsize{8}{9}\selectfont, before upper={\setlength{\parskip}{0pt}\setlength{\topsep}{0pt}\setlength{\partopsep}{0pt}}, boxsep=1.5pt, left=4pt, right=4pt, top=2pt, bottom=2pt, beforeafter skip=2pt, title={Prompt for evaluating Reference and Motion Fidelity}]
\begin{verbatim}
SYSTEM:
You are a strict industrial visual-fidelity judge. Compare the reference image against
generated-video frames on a 0-100 scale. Prioritize machine/object identity, geometry,
component count, proportions, material boundaries, labels, surface continuity, and absence
of hallucinated parts. Do not penalize the viewpoint shift requested by an orbit, dolly,
pan, or crane task. Photorealism without structural fidelity must score low.

USER:
Reference image: [source reference image]
Video frames: [chronologically sampled generated-video frames]
Camera motion type: {motion_type}
Sample context: {task_context_including_operator_evidence}
Compare reference preservation and requested camera-motion execution separately. The
combined score is 70% reference preservation plus 30% motion execution. For static tasks,
motion execution means camera stability.

Scoring rubric (apply separately to reference and motion sub-scores):
90-100: reference identity/layout preserved; the requested camera path is complete.
70-89: minor appearance drift or small camera-speed/path deviations.
50-69: localized identity/layout errors or partly executed camera motion.
25-49: major structural drift or largely wrong/incomplete camera motion.
0-24: reference replacement, or absent/opposite requested camera motion.
Reference penalties affect only reference_preservation_score (weight 0.70).
Motion penalties affect only motion_execution_score (weight 0.30).
Example: reference=80, motion=40 gives score=0.70*80+0.30*40=68.
For static tasks, score unintended camera drift in the motion sub-score.

Return exactly one JSON object, without markdown:
{"score":0-100,"reference_preservation_score":0-100,"motion_execution_score":0-100,
 "reasoning":"concise visible evidence","failure_modes":[],"confidence":0-1,"evidence_frames":[]}
\end{verbatim}
\end{tcolorbox}

\begin{tcolorbox}[enhanced, breakable, skin first=enhanced, skin middle=enhanced, skin last=enhanced, colback=gray!5, colframe=black!60, colbacktitle=gray!25, coltitle=black, fonttitle=\bfseries\small, fontupper=\fontsize{8}{9}\selectfont, before upper={\setlength{\parskip}{0pt}\setlength{\topsep}{0pt}\setlength{\partopsep}{0pt}}, boxsep=1.5pt, left=4pt, right=4pt, top=2pt, bottom=2pt, beforeafter skip=2pt, title={Prompt for evaluating Application Usefulness and Event Coverage}]
\begin{verbatim}
SYSTEM:
You are a strict industrial application-value judge. Score whether the clip is practically
usable for the stated industrial application, not merely photorealistic. Penalize missing
decision-critical events, ambiguous hazards or defects, unusable inspection views, wrong
operational consequences, and misleading context that could lead to a wrong industrial
decision.

USER:
[Chronologically sampled generated-video frames]
Rate industrial application usefulness (0-100).
Shown frames: {sampled_frame_indices}
Sample context: {application_objective, event_graph, required_observable_events,
 decision_relevant_elements, application_success_criteria, misleading_failure_modes,
 operator_evidence}

Scoring rubric:
90-100: directly usable; all required events and decision elements are clear.
70-89: mostly usable; minor omissions do not change the decision.
50-69: partially useful but missing important evidence.
25-49: weak usefulness; objective ambiguous or misleading.
0-24: unusable; critical event missing or workflow contradicted.

Check each item in {required_observable_events} exactly once, in the given order. Copy
each event string exactly. Do not split a single annotated event into multiple checks.

Return exactly one JSON object, without markdown:
{"score":0-100,"observable_event_coverage":0-100,
 "required_event_checks":[{"event":"exact event text","present":true_or_false,
  "evidence":"brief visible evidence"}, ...],
 "reasoning":"concise application evidence","failure_modes":[],
 "confidence":0-1,"evidence_frames":[]}
\end{verbatim}
\end{tcolorbox}

\clearpage

\subsection{Analysis of Judge Models}
\label{app:judge_selection}
\paragraph{Calibration against human judgments.}
We calibrate the candidate judges on 40 blinded pairs balanced across the five industrial domains and ten generation models, using human-majority preferences as ground truth. Each judge scores both clips across all six axes, and its pairwise choice follows the sign of the raw score difference on the designated primary axis, with ties counted as abstentions. As summarized in Table~\ref{tab:judge-calibration}, we select GPT-5.6 Sol for full evaluation because of its higher human agreement and lower abstention rate.
\begin{table}[!ht]\centering
\caption{Agreement with the human majority on 40 blinded pairs. Each judge produces 480 valid axis responses. Agreement uses decisive pairs, whereas Overall Acc. counts abstentions as incorrect. Shared-19 Agr. uses the 19 pairs on which all three judges are decisive. Parentheses give exact counts. Best and second-best values in each column are bold and underlined, respectively (lower abstention is better).}\label{tab:judge-calibration}
\setlength{\tabcolsep}{3pt}\renewcommand{\arraystretch}{1.12}\small
\begin{tabular*}{\textwidth}{@{\extracolsep{\fill}}lrrrrr@{}}\toprule
\textbf{Judge} & \textbf{Decisive} & \shortstack{\textbf{Abstention}\\(\%)} & \shortstack{\textbf{Agreement}\\(\%)} & \shortstack{\textbf{Overall Acc.}\\(all 40, \%)} & \shortstack{\textbf{Shared-19}\\\textbf{Agr.} (\%)}\\\midrule
Qwen3-VL-235B & 24 & 40.0 & 62.5 (15/24) & 37.5 (15/40) & 68.4 (13/19)\\
GPT-5.6 Sol & \textbf{34} & \textbf{15.0} & \textbf{79.4 (27/34)} & \textbf{67.5 (27/40)} & \textbf{89.5 (17/19)}\\
Gemini 3.1 Pro Preview & \underline{33} & \underline{17.5} & \underline{66.7 (22/33)} & \underline{55.0 (22/40)} & \underline{73.7 (14/19)}\\
\bottomrule\end{tabular*}\end{table}

\clearpage
\paragraph{Geometry and temporal consistency of one grasp.}
Figure~\ref{fig:judge_selection_pair04} examines one gear grasp through GI and TC. GPT-5.6 Sol distinguishes continuous motion from deformation of the grasp interface. Qwen3-VL-235B instead treats B's drift as tolerable, assigning GI 88 to both clips. Gemini 3.1 Pro Preview reports defects in both clips, including melting teeth in A (GI $40$) and morphing of its robot, cables, and gear (TC $32$). While the human majority prefers A, the summary cards contrast both sides of each judge's reasoning (full rationales are included in the accompanying code and data archive).
\begin{center}
\makebox[\textwidth][c]{\includegraphics[width=\textwidth]{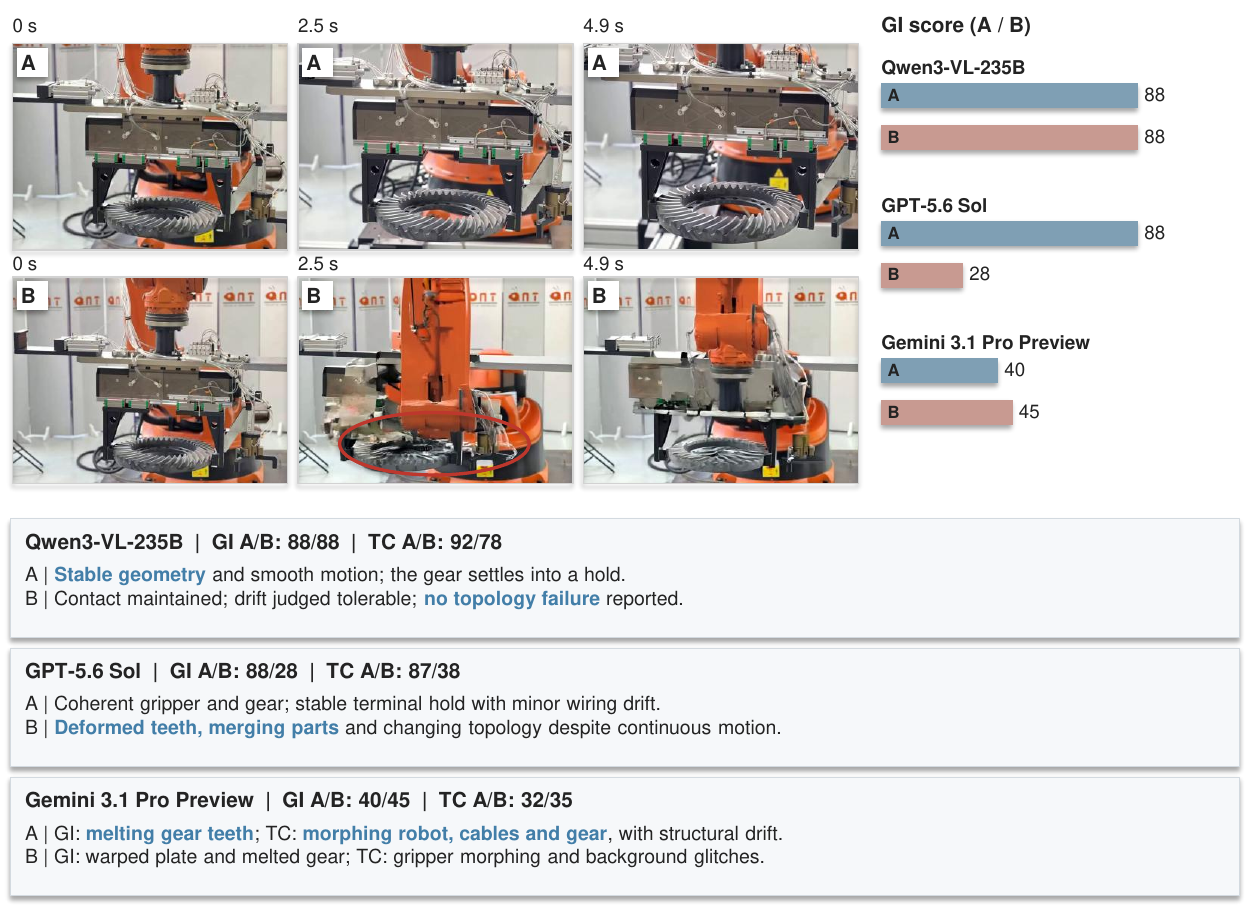}}
\captionof{figure}{One gear-grasp case (\texttt{erob\_193}), analyzed jointly for geometric integrity (GI) and temporal consistency (TC). A/B frames at 0, 2.5, and 4.9 seconds accompany raw GI scores. The cards give GI/TC scores and concise judge rationales for both clips. The red ellipse marks B's gear region, while blue highlights key phrases in the summaries.}
\label{fig:judge_selection_pair04}
\end{center}

\clearpage
\paragraph{Reference preservation and camera execution.}
Figure~\ref{fig:judge_stairs_rm} shows a separate stair-climbing pair. At 1.5 seconds (the middle B panel), GPT-5.6 Sol identifies an added dark structure. The first and last B panels retain similar railing alignment, illustrating its concern about the requested $45^{\circ}$ orbit. Qwen3-VL-235B judges the orbit executed but penalizes tracking drift, whereas Gemini 3.1 Pro Preview emphasizes deformed legs and body geometry in both clips. The human majority prefers A. Although all three judges receive the same operator summary (Appendix~\ref{app:judge-prompts}), they weigh visual anomalies and tracking cues differently.
\begin{center}
\makebox[\textwidth][c]{\includegraphics[width=\textwidth]{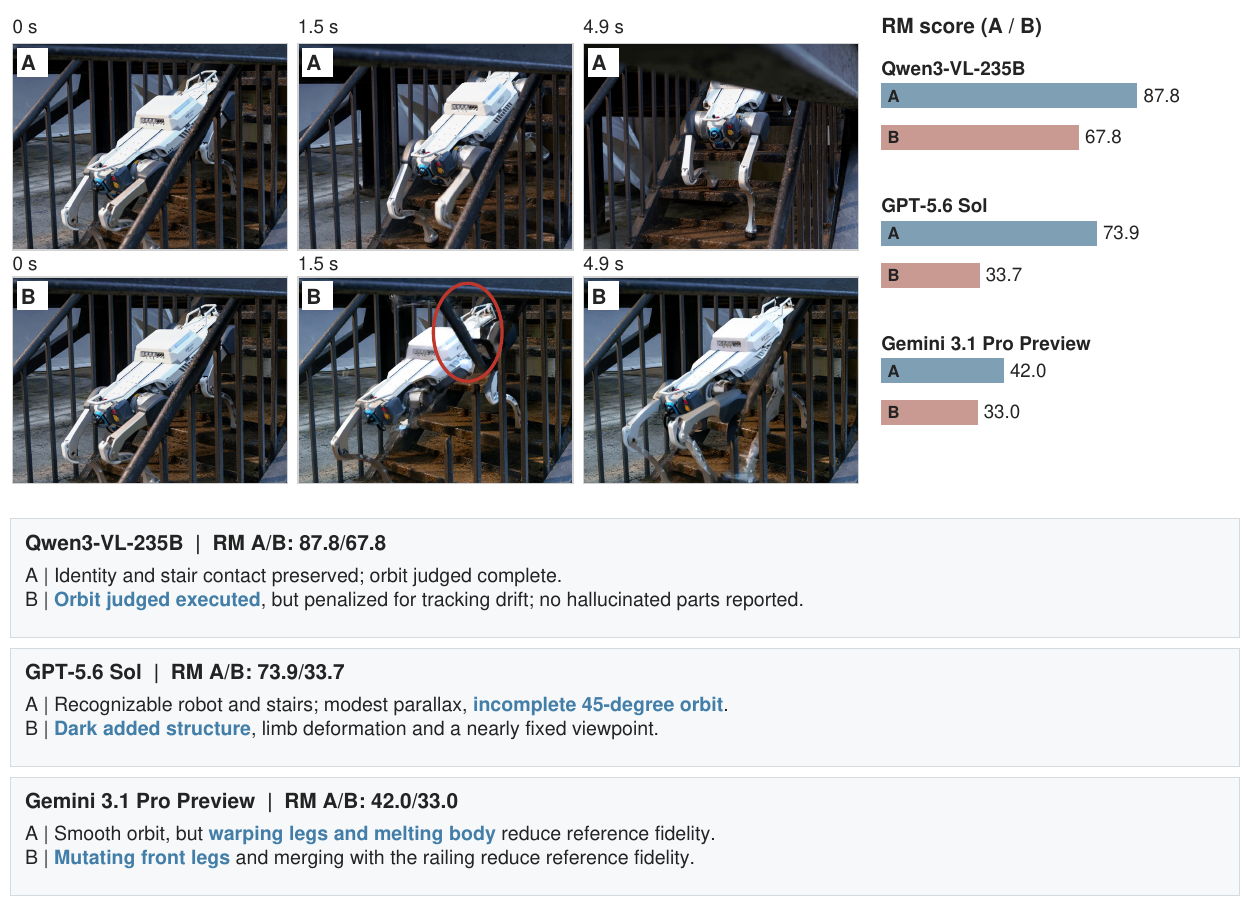}}
\captionof{figure}{Reference and motion fidelity (RM) for a stair-climbing robot (\texttt{erob\_032}). A/B frames at 0, 1.5, and 4.9 seconds accompany raw RM scores and both sides of each judge's reasoning. The red ellipse locates the dark structure in B's middle frame.}
\label{fig:judge_stairs_rm}
\end{center}

\clearpage

\subsection{Weakness Target Definitions and Evidence Mapping}\label{app:weakness}
\begin{table}[!ht]\centering
\caption{Weakness targets and evidence sources. Each target has one directly judged binary question per task. The fallback column lists the alternatives available when a direct answer is missing.}\label{tab:weakness-definitions}
\setlength{\tabcolsep}{4pt}\renewcommand{\arraystretch}{1.15}\small
\begin{tabular}{@{}p{.24\textwidth}p{.53\textwidth}p{.18\textwidth}@{}}\toprule
\textbf{Target} & \textbf{Industrial meaning} & \textbf{Fallback evidence}\\\midrule
W1: Causal chain & The requested trigger, action, and consequence form a visible causal chain. & IL axis\\\addlinespace[3pt]
W2: Required event & The required operation or event is visible and unambiguous. & All event checks\\\addlinespace[3pt]
W3: No misleading failure & The clip avoids misleading visual artifacts or false operational cues. & None\\\addlinespace[3pt]
W4: Geometry/topology & Component counts, connectivity, rigid structures, and unaffected regions are preserved. & GI axis\\\addlinespace[3pt]
W5: Physics & Gravity, contact, load transfer, material response, and propagation are feasible. & PP axis\\\addlinespace[3pt]
W6: Temporal & Object identity, appearance, and state evolve continuously, without flicker or abrupt jumps. & TC axis\\\addlinespace[3pt]
W7: Reference & Reference identity, layout, background, and unaffected regions are preserved. & RM axis\\\addlinespace[3pt]
W8: Camera motion & Requested camera motion is executed, or the view stays stable when static. & Camera-motion diagnostic$^\dagger$\\\addlinespace[3pt]
W9: Application support & Visible evidence supports the intended industrial decision. & AU axis\\\addlinespace[3pt]
\bottomrule\end{tabular}
\par\smallskip\begin{minipage}{\textwidth}\footnotesize
$\dagger$ The auxiliary camera-motion diagnostic estimates global displacement, scale change, or viewpoint angle from feature tracks and optical flow, then compares it with the requested pan, dolly, orbit, or static view on a 0--100 scale. It is separate from the RM judge's motion sub-score and does not impose a FORGE-CAP limit.
\end{minipage}\end{table}

Each task contains one binary question for each target W1--W9. A target passes when the answer matches the expected answer, including the negative polarity of W3. All 5,000 model--task evaluations use these direct judgments.

When direct answers are missing in downstream or external evaluations, Table~\ref{tab:weakness-definitions} specifies the available fallbacks, with W2 requiring all event checks to pass. Numerical proxies use a diagnostic threshold of $60$ before event gating, with FORGE-CAP already applied to technical-axis scores.

\par
\clearpage
\subsection{Detailed Results by Domain and Weakness Target}\label{app:detailed-results}
\begin{table}[H]
\captionsetup{position=top}\caption{Results by industrial domain (100 tasks per domain). Cov. is mean required-event coverage (\%); Score is the mean task-level product of capped quality and coverage. Best and second-best values in each column are bold and underlined, respectively.}\label{tab:domain-results}\centering
\setlength{\tabcolsep}{2.0pt}\renewcommand{\arraystretch}{1.07}\footnotesize
\resizebox{\textwidth}{!}{\begin{tabular}{@{}l r@{\hspace{3pt}}r@{\hspace{10pt}}r@{\hspace{3pt}}r@{\hspace{10pt}}r@{\hspace{3pt}}r@{\hspace{10pt}}r@{\hspace{3pt}}r@{\hspace{10pt}}r@{\hspace{3pt}}r@{}}\toprule
\multirow{2}{*}{\textbf{Models}} & \multicolumn{2}{c}{\shortstack{\textbf{Visual}\\\textbf{security}}} & \multicolumn{2}{c}{\shortstack{\textbf{Embodied}\\\textbf{robotics}}} & \multicolumn{2}{c}{\shortstack{\textbf{Heavy-load}\\\textbf{construction}}} & \multicolumn{2}{c}{\shortstack{\textbf{Precision}\\\textbf{defect}}} & \multicolumn{2}{c}{\shortstack{\textbf{Extreme}\\\textbf{emergency}}}\\
\cmidrule(lr){2-3}\cmidrule(lr){4-5}\cmidrule(lr){6-7}\cmidrule(lr){8-9}\cmidrule(lr){10-11}
 & Cov. & \textbf{Score} & Cov. & \textbf{Score} & Cov. & \textbf{Score} & Cov. & \textbf{Score} & Cov. & \textbf{Score}\\\midrule
\rowcolor{black!12}\multicolumn{11}{l}{Closed-source models}\\
Wan 3.0 & \textbf{57.67} & \textbf{40.12} & \textbf{48.67} & \textbf{31.66} & \textbf{47.00} & \textbf{30.12} & \textbf{54.67} & \textbf{34.62} & \underline{49.00} & \underline{34.66}\\
Seedance 2.5 & \underline{52.67} & \underline{36.89} & \underline{43.00} & \underline{27.96} & 38.67 & \underline{24.27} & \underline{46.00} & \underline{30.99} & \textbf{53.00} & \textbf{37.60}\\
Kling 3.0 Standard & 44.33 & 32.56 & 36.67 & 22.09 & 34.00 & 22.28 & 39.33 & 25.66 & 46.67 & 31.72\\
Veo 3.1 Fast & 44.00 & 28.40 & 33.33 & 20.90 & \underline{39.67} & 23.91 & 31.33 & 19.35 & 40.33 & 26.70\\
\rowcolor{black!12}\multicolumn{11}{l}{Open-source models}\\
HunyuanVideo 1.5 & 28.00 & 13.32 & 29.67 & 16.40 & 30.33 & 15.79 & 28.00 & 14.26 & 38.00 & 18.73\\
Wan 2.2 & 23.67 & 12.97 & 29.00 & 16.69 & 28.33 & 15.66 & 21.00 & 11.42 & 38.00 & 21.54\\
MiniMax H3 & 25.33 & 13.82 & 23.33 & 12.70 & 29.33 & 14.24 & 29.00 & 16.41 & 32.33 & 18.71\\
HunyuanVideo 1.5 Distill & 27.67 & 12.25 & 26.33 & 13.75 & 28.33 & 13.48 & 30.00 & 15.87 & 36.67 & 17.47\\
Wan 2.1 & 17.67 & 8.88 & 33.00 & 19.32 & 27.00 & 14.98 & 21.67 & 11.76 & 21.67 & 12.47\\
CogVideoX 1.5 & 17.33 & 6.21 & 17.67 & 6.32 & 24.67 & 8.52 & 17.33 & 7.05 & 23.00 & 10.86\\
\bottomrule\end{tabular}}\end{table}

\begin{minipage}{\textwidth}
\paragraph{Domain-dependent rankings.}
As detailed in Table~\ref{tab:domain-results}, Seedance 2.5 leads extreme emergency with a Score of $37.60$, ahead of Wan 3.0 at $34.66$, accompanied by higher event coverage ($53.00\%$ versus $49.00\%$). This reverses their overall ranking. Embodied robotics and heavy-load construction are more demanding for the leading models: Seedance 2.5 scores $27.96$ and $24.27$ in these domains, and Kling 3.0 Standard scores $22.09$ and $22.28$. Both domains require persistent component identity, contact, and load relationships throughout an operation. Veo 3.1 Fast instead scores lowest on precision defects ($19.35$), where a localized anomaly must remain distinguishable from the unchanged surrounding asset. These cross-domain shifts cannot be explained by uniform variations in visual quality.
\end{minipage}

\par
\clearpage
\begin{table}[H]
\captionsetup{position=top}\centering\caption{Weakness-target pass rates (\%). Columns W1--W9 follow Table~\ref{tab:weakness-definitions}. Each entry uses the evidenced pass-plus-fail denominator; each model has 500 evidenced tasks per target. Mean averages the ten models. Best and second-best values in each column are bold and underlined, respectively.}\label{tab:weakness-matrix}
\setlength{\tabcolsep}{2.0pt}\renewcommand{\arraystretch}{1.07}\fontsize{10}{11.5}\selectfont
\begin{tabular*}{\textwidth}{@{\extracolsep{\fill}}l*{9}{r}@{}}\toprule
\textbf{Models} & \shortstack{\textbf{W1}\\Causal} & \shortstack{\textbf{W2}\\Event} & \shortstack{\textbf{W3}\\No-mislead} & \shortstack{\textbf{W4}\\Geom.} & \shortstack{\textbf{W5}\\Phys.} & \shortstack{\textbf{W6}\\Temp.} & \shortstack{\textbf{W7}\\Ref.} & \shortstack{\textbf{W8}\\Camera} & \shortstack{\textbf{W9}\\App.}\\\midrule
\rowcolor{black!12}\multicolumn{10}{l}{Closed-source models}\\
Wan 3.0 & \textbf{22.4} & \textbf{60.8} & 41.8 & 33.2 & \underline{48.0} & \underline{54.8} & \underline{49.6} & \underline{77.2} & \textbf{15.0}\\
Seedance 2.5 & \underline{18.4} & \underline{53.0} & \textbf{44.4} & \textbf{41.4} & \textbf{50.8} & \textbf{66.4} & \textbf{55.2} & \textbf{79.0} & \underline{12.0}\\
Kling 3.0 Standard & 13.2 & 50.0 & \underline{43.8} & \underline{39.8} & 43.6 & 52.4 & 45.8 & 73.6 & 8.8\\
Veo 3.1 Fast & 15.4 & 48.0 & 43.6 & 31.2 & 46.6 & 54.6 & 37.8 & 68.4 & 10.4\\
\rowcolor{black!12}\multicolumn{10}{l}{Open-source models}\\
HunyuanVideo 1.5 & 2.0 & 38.4 & 38.8 & 4.2 & 7.0 & 8.2 & 5.8 & 54.6 & 1.8\\
Wan 2.2 & 5.4 & 34.6 & 40.6 & 19.6 & 27.8 & 30.4 & 24.2 & 57.2 & 2.6\\
MiniMax H3 & 2.6 & 35.4 & 40.0 & 7.6 & 13.2 & 16.8 & 14.0 & 54.0 & 1.6\\
HunyuanVideo 1.5 Distill & 1.2 & 39.6 & 32.4 & 3.6 & 4.8 & 7.8 & 5.2 & 53.8 & 1.4\\
Wan 2.1 & 6.0 & 31.2 & 39.6 & 30.8 & 31.8 & 34.4 & 34.0 & 56.0 & 2.8\\
CogVideoX 1.5 & 0.6 & 26.6 & 32.2 & 6.0 & 4.6 & 5.8 & 6.6 & 40.4 & 0.0\\
\midrule
\textbf{Mean} & 8.7 & 41.8 & 39.7 & 21.7 & 27.8 & 33.2 & 27.8 & 61.4 & 5.6\\
\bottomrule\end{tabular*}\end{table}

\begin{minipage}{\textwidth}
\paragraph{Divergence between fidelity and task completion.}
Table~\ref{tab:weakness-matrix} shows that Seedance 2.5 leads all six diagnostics W3--W8, including misleading-cue avoidance, geometry, physics, temporal coherence, reference preservation, and camera execution. Wan 3.0 nevertheless leads causal-chain completion (W1: $22.4\%$ versus $18.4\%$), required-event presence (W2: $60.8\%$ versus $53.0\%$), and application support (W9: $15.0\%$ versus $12.0\%$). This separation is consistent with Wan 3.0's higher overall Score ($34.23$ versus $31.54$): strong structural and temporal fidelity can coexist with missing task-critical evidence. Across models, camera execution reaches $61.4\%$, while causal-chain completion and application support remain at $8.7\%$ and $5.6\%$. Improving camera motion alone therefore leaves the central industrial reasoning and usefulness gap unresolved.
\end{minipage}

\clearpage

\subsection{More Visualizations}\label{app:more_visualizations}
\begingroup\raggedright
Figures~\ref{fig:a4-erob_140}--\ref{fig:a4-vsec_193} compare all ten models on one task from each industrial domain. Each comparison spans two pages: (a) is the reference and instruction, and (b)--(k) are the ten model strips. Columns show 0, 1.25, 2.5, 3.75, and 4.75 seconds.\par
\endgroup
\medskip
\noindent\makebox[\textwidth][c]{\begin{minipage}{\textwidth}\captionsetup{type=figure,hypcap=false}
\centering
\includegraphics[page=1,width=\linewidth,height=.84\textheight,keepaspectratio]{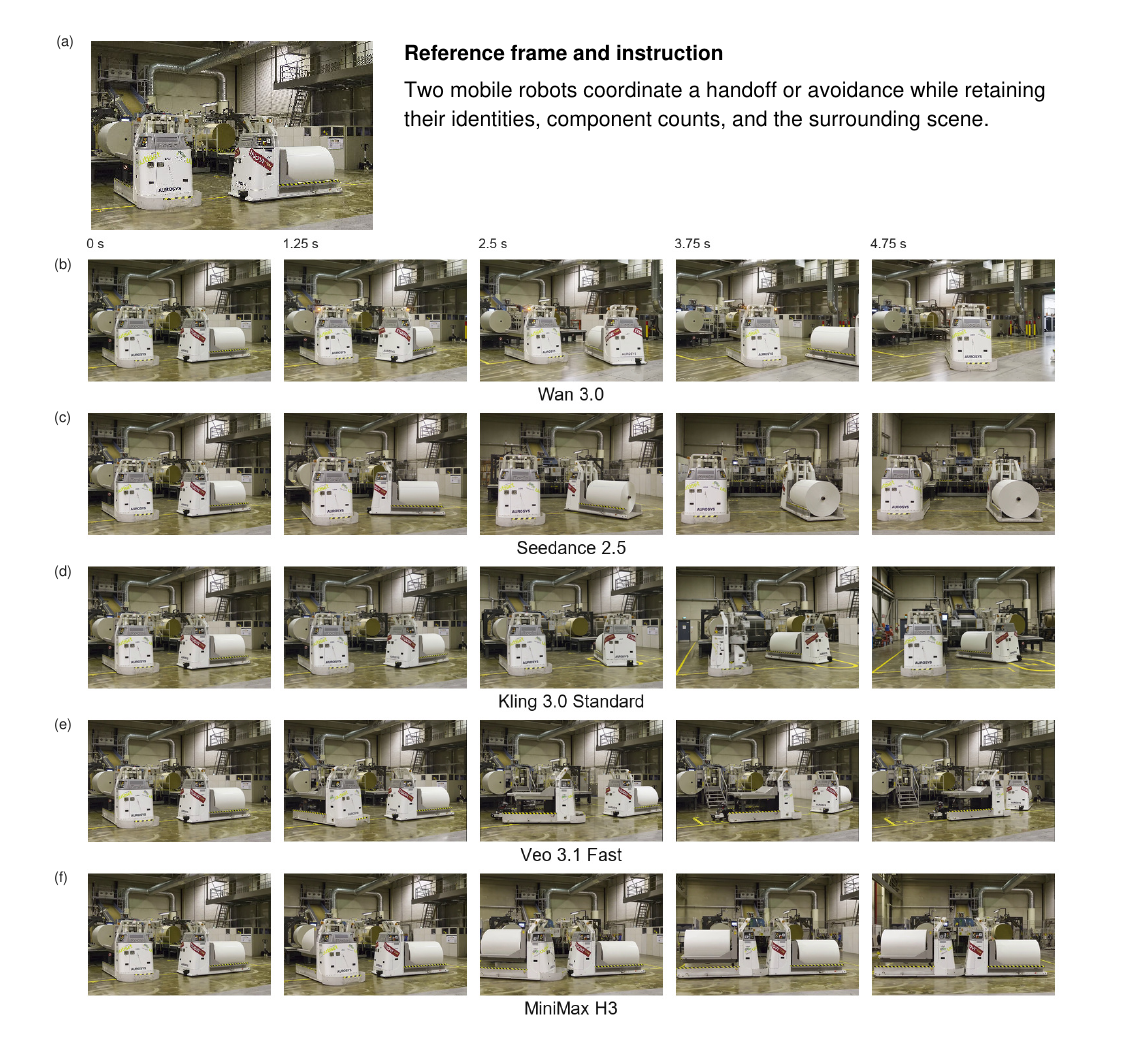}
\caption{Qualitative comparison of robot coordination (Embodied Robotics, \texttt{erob\_140}), showing identity and component-count preservation during handoff or avoidance. Panels (a)--(f). The remaining models follow on the next page.}
\label{fig:a4-erob_140}
\end{minipage}}

\clearpage
\vspace*{\fill}
\noindent\makebox[\textwidth][c]{\begin{minipage}{\textwidth}
\centering
\includegraphics[page=2,width=\linewidth,height=.94\textheight,keepaspectratio]{FORGE_Bench_ICLR_v5.0/figures/appendix_A4_gallery_preview.pdf}
\par\smallskip
{\small\textbf{Figure~\thefigure\ (continued).}}
\end{minipage}}\par
\vspace*{\fill}

\clearpage
\vspace*{\fill}
\noindent\makebox[\textwidth][c]{\begin{minipage}{\textwidth}\captionsetup{type=figure,hypcap=false}
\centering
\includegraphics[page=3,width=\linewidth,height=.94\textheight,keepaspectratio]{FORGE_Bench_ICLR_v5.0/figures/appendix_A4_gallery_preview.pdf}
\caption{Qualitative comparison of a storage-tank flash fire (Extreme Emergency, \texttt{emerg\_170}), showing source localization and propagation along the pipe route. Panels (a)--(f). The remaining models follow on the next page.}
\label{fig:a4-emerg_170}
\end{minipage}}\par
\vspace*{\fill}

\clearpage
\vspace*{\fill}
\noindent\makebox[\textwidth][c]{\begin{minipage}{\textwidth}
\centering
\includegraphics[page=4,width=\linewidth,height=.94\textheight,keepaspectratio]{FORGE_Bench_ICLR_v5.0/figures/appendix_A4_gallery_preview.pdf}
\par\smallskip
{\small\textbf{Figure~\thefigure\ (continued).}}
\end{minipage}}\par
\vspace*{\fill}

\clearpage
\vspace*{\fill}
\noindent\makebox[\textwidth][c]{\begin{minipage}{\textwidth}\captionsetup{type=figure,hypcap=false}
\centering
\includegraphics[page=5,width=\linewidth,height=.94\textheight,keepaspectratio]{FORGE_Bench_ICLR_v5.0/figures/appendix_A4_gallery_preview.pdf}
\caption{Qualitative comparison of a coordinated crane lift (Heavy-load Construction, \texttt{hload\_002}), showing suspended-load continuity and the two lifting connections. Panels (a)--(f). The remaining models follow on the next page.}
\label{fig:a4-hload_002}
\end{minipage}}\par
\vspace*{\fill}

\clearpage
\vspace*{\fill}
\noindent\makebox[\textwidth][c]{\begin{minipage}{\textwidth}
\centering
\includegraphics[page=6,width=\linewidth,height=.94\textheight,keepaspectratio]{FORGE_Bench_ICLR_v5.0/figures/appendix_A4_gallery_preview.pdf}
\par\smallskip
{\small\textbf{Figure~\thefigure\ (continued).}}
\end{minipage}}\par
\vspace*{\fill}

\clearpage
\vspace*{\fill}
\noindent\makebox[\textwidth][c]{\begin{minipage}{\textwidth}\captionsetup{type=figure,hypcap=false}
\centering
\includegraphics[page=7,width=\linewidth,height=.94\textheight,keepaspectratio]{FORGE_Bench_ICLR_v5.0/figures/appendix_A4_gallery_preview.pdf}
\caption{Qualitative comparison of a localized solder bridge (Precision Defect, \texttt{pdef\_002}), showing defect localization and preservation of the surrounding circuit. Panels (a)--(f). The remaining models follow on the next page.}
\label{fig:a4-pdef_002}
\end{minipage}}\par
\vspace*{\fill}

\clearpage
\vspace*{\fill}
\noindent\makebox[\textwidth][c]{\begin{minipage}{\textwidth}
\centering
\includegraphics[page=8,width=\linewidth,height=.94\textheight,keepaspectratio]{FORGE_Bench_ICLR_v5.0/figures/appendix_A4_gallery_preview.pdf}
\par\smallskip
{\small\textbf{Figure~\thefigure\ (continued).}}
\end{minipage}}\par
\vspace*{\fill}

\clearpage
\vspace*{\fill}
\noindent\makebox[\textwidth][c]{\begin{minipage}{\textwidth}\captionsetup{type=figure,hypcap=false}
\centering
\includegraphics[page=9,width=\linewidth,height=.94\textheight,keepaspectratio]{FORGE_Bench_ICLR_v5.0/figures/appendix_A4_gallery_preview.pdf}
\caption{Qualitative comparison of equipment-cabinet smoke (Visual Security, \texttt{vsec\_193}), showing the hazard source, protective response, and cabinet identity. Panels (a)--(f). The remaining models follow on the next page.}
\label{fig:a4-vsec_193}
\end{minipage}}\par
\vspace*{\fill}

\clearpage
\vspace*{\fill}
\noindent\makebox[\textwidth][c]{\begin{minipage}{\textwidth}
\centering
\includegraphics[page=10,width=\linewidth,height=.94\textheight,keepaspectratio]{FORGE_Bench_ICLR_v5.0/figures/appendix_A4_gallery_preview.pdf}
\par\smallskip
{\small\textbf{Figure~\thefigure\ (continued).}}
\end{minipage}}\par
\vspace*{\fill}

\end{document}